\documentclass{article}
\usepackage{iclr2027_conference,times}
\usepackage[T1]{fontenc}
\usepackage{amsmath,amssymb,graphicx,booktabs,array,xcolor,colortbl}
\usepackage{wrapfig,needspace}
\usepackage[hidelinks]{hyperref}
\usepackage{url,microtype,placeins}
\newcommand{\appref}[1]{\mbox{\hyperref[#1]{Appendix~\ref*{#1}}}}

\title{CoRe-WAM: Condition-Aligned Distillation\\
and Recurrent Action Refinement for\\
Efficient World-Action Models}
\iclrfinalcopy
\providecommand{\XeTeXLinkBox}[1]{#1}
\newcommand{\mailicon}{%
  \begingroup
  \setlength{\unitlength}{0.58pt}%
  \begin{picture}(12,9)
    \linethickness{0.31pt}
    \put(0,0){\framebox(12,9){}}
    \qbezier(0,9)(3,6.5)(6,4)
    \qbezier(6,4)(9,6.5)(12,9)
    \qbezier(0,0)(2.5,2.4)(5,4.8)
    \qbezier(7,4.8)(9.5,2.4)(12,0)
  \end{picture}%
  \endgroup}
\author{Feiyang Fu\textsuperscript{\normalfont 1}\qquad
  Jianrong Zhang\textsuperscript{\normalfont 1}\qquad
  Hehe Fan\textsuperscript{\normalfont 1,2,3\,\href{mailto:hehefan@zju.edu.cn}{\XeTeXLinkBox{\mailicon}}}\\[3pt]
  \normalfont\small\textsuperscript{1}\,College of Artificial Intelligence, Zhejiang University\\
  \normalfont\small\textsuperscript{2}\,State Key Laboratory of Computer-Aided Design and Computer Graphics, Zhejiang University\\
  \normalfont\small\textsuperscript{3}\,Institute of Fundamental and Transdisciplinary Research, Zhejiang University\\[2pt]
  \normalfont Correspondence to: Hehe Fan \href{mailto:hehefan@zju.edu.cn}{\textless{}\texttt{hehefan@zju.edu.cn}\textgreater{}}}
\hypersetup{pdfauthor={Feiyang Fu, Jianrong Zhang, Hehe Fan},
  pdftitle={CoRe-WAM: Condition-Aligned Distillation and Recurrent Action Refinement for Efficient World-Action Models}}
\begin{document}
\raggedbottom
\maketitle

\begin{abstract}
World-Action Models (WAMs) integrate world prediction with action generation, but iterative sampling increases inference latency during closed-loop control. Reducing this latency is therefore important for timely action updates in response to new observations. In this paper, we focus on the sequential formulation, which first predicts future videos and then generates actions conditioned on them, rather than jointly sampling both modalities. Distribution Matching Distillation (DMD) offers a way to accelerate both stages by training few-step generators with distribution-level supervision. However, a direct branch-wise DMD adaptation that retains ground-truth video conditioning for action matching introduces a mismatch with the student-generated futures used at inference. Moreover, video distribution matching alone provides no explicit action-level feedback for updating the predicted futures. To address these issues, we propose CoRe-WAM, a framework that combines Condition-Aligned Distribution Matching Distillation (CA-DMD) with Recurrent Action Refinement (RAR).
CA-DMD shares the same student-generated future across the action sampler and both the teacher and fake action score models. A vector--Jacobian product (VJP) further propagates the action distribution-matching gradient through the action sampler to the video generator, incorporating downstream action feedback alongside video distribution matching. During inference, RAR constructs a proposal from the final action latent of the preceding chunk and refines the noise-perturbed proposal under the current video prediction. Experiments on RoboTwin 2.0, LIBERO, and LIBERO-Plus demonstrate competitive manipulation performance with significantly reduced inference latency. On RoboTwin 2.0, our method reduces the mean inference latency per recurrent chunk from $5443.70$\,ms for the original LingBot-VA teacher to $281.38$\,ms on an NVIDIA PRO~6000 GPU, yielding a $19.35\times$ speedup. \href{https://github.com/feiyangfu/CoRe-WAM}{\underline{Code URL}}
\end{abstract}

\section{Introduction}

World-Action Models (WAMs) integrate predictive world modeling with action generation, providing representations of future scene evolution to guide robot control \citep{yuan2026fastwam,chen2026lawam}. Diffusion and flow models are widely adopted for video and action generation in WAMs, but their iterative sampling requires a large number of function evaluations (NFEs) \citep{li2026lingbotva,bi2025motus,dreamzero2026}. This sampling cost significantly increases inference latency during closed-loop control. We focus on the sequential formulation in which a policy first predicts a future video from the interaction context and then generates an action chunk conditioned on that prediction. Since the action sampler depends on the video prediction, both sampling stages must be completed sequentially before each action chunk is executed. Therefore, reducing the NFEs while preserving manipulation performance is important for timely action updates in response to new observations.

Step distillation addresses this sampling cost by training a student to approximate multi-step generation with fewer sampling steps. Distribution matching distillation (DMD) provides distribution-level supervision by matching the student distribution to a target distribution \citep{yin2024dmd,yin2024dmd2}.
For a sequential WAM, a direct adaptation applies separate video and action distribution matching (DM) losses under the original training conditions, which introduces two issues. First, the video DM loss matches student-generated futures, whereas the action DM loss is evaluated under ground-truth future frames. During inference, the action sampler instead receives student-generated futures. Consequently, matching actions under ground-truth futures does not directly constrain their distribution under the predicted futures encountered during execution. Second, the video DM objective measures discrepancies between student and teacher video distributions, but does not directly evaluate the actions generated from the predicted futures. Video updates based on this objective alone therefore lack explicit feedback on how the predicted futures should change to reduce the mismatch between student and teacher action distributions.

To address these limitations, we propose \textbf{CoRe-WAM}, a framework that combines Condition-Aligned Distribution Matching Distillation (\textbf{CA-DMD}) with Recurrent Action Refinement (\textbf{RAR}) for efficient sequential WAM inference.
To resolve the conditioning mismatch, CA-DMD unifies the video condition during action distillation by feeding the identical student-generated future to the action sampler, the teacher score model, and the fake score model. Under this shared video condition, the action DM loss matches the student action distribution to the teacher action distribution. Furthermore, to make video generation sensitive to downstream control requirements, we propagate the action DM gradient through the action sampler back to the predicted video via a Vector--Jacobian Product (VJP), effectively guiding video updates with direct action-level feedback.

\begin{wrapfigure}{r}{0.50\textwidth}
\centering
\includegraphics[width=\linewidth]{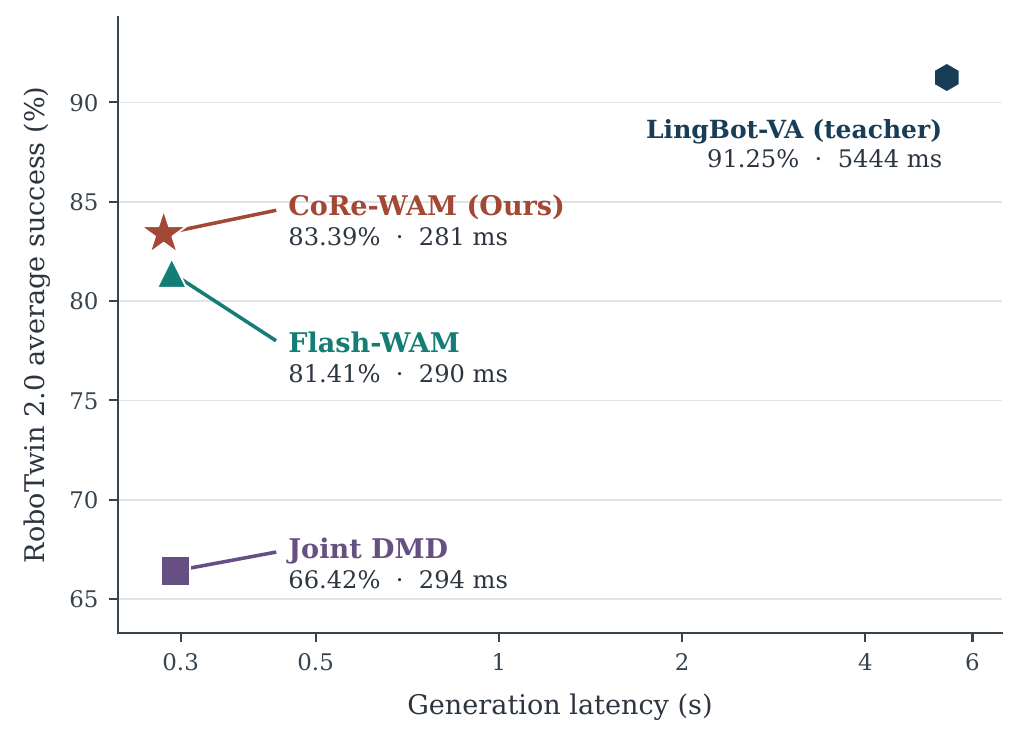}
\caption{Success and latency on RoboTwin 2.0. Latency is measured locally and averaged over recurrent chunks on an NVIDIA PRO~6000 GPU.}
\label{fig:efficiency-preview}
\end{wrapfigure}

While CA-DMD enables few-step generation within individual chunks, closed-loop manipulation inherently requires temporal coherence across chunk boundaries. We introduce RAR, which repeats the preceding chunk's terminal action latent to form a proposal, perturbs the proposal with Gaussian noise, and refines the noisy proposal under the current video prediction. Our approach reuses recent action information as a starting point while allowing updated observations to guide the next action sequence.

We evaluate CoRe-WAM on three widely used datasets, \textit{i.e.}, RoboTwin 2.0, LIBERO, and LIBERO-Plus. The results demonstrate competitive manipulation performance at the reduced sampling budget. On RoboTwin 2.0, our framework reduces the mean inference latency per recurrent chunk from $5443.70$\,ms for the original LingBot-VA teacher to $281.38$\,ms on an NVIDIA PRO~6000 GPU, yielding a $19.35\times$ speedup. Figure~\ref{fig:efficiency-preview} summarizes the success--latency comparison. At comparable recurrent-chunk latency, our approach achieves a higher average success rate on RoboTwin 2.0 than Joint DMD and the consistency-distillation baseline Flash-WAM \citep{akbari2026flashwam}.

Our contributions are summarized as follows:
\begin{itemize}
    \item We propose CoRe-WAM for efficient sequential WAM inference. We evaluate it on RoboTwin 2.0, LIBERO, and LIBERO-Plus. The results demonstrate improved manipulation success over Joint DMD under a low sampling budget and substantially reduced inference latency relative to the original teacher.
    \item We develop CA-DMD to match student and teacher action distributions under student-generated futures, aligning video conditions between distillation and inference. A VJP propagates action DM feedback through the action sampler to guide video updates, which applies explicit action-level feedback alongside video distribution matching.
    \item We introduce RAR, a training-free warm-start strategy that reuses recent actions for one-evaluation refinement under the current video prediction.
\end{itemize}

\section{Background and Related Work}
\label{sec:preliminaries}

\subsection{World-Action Models}

Video prediction connects visual dynamics with robot control through video planning, interactive simulation, and video--action pretraining \citep{du2023unipi,yang2023unisim,wu2023gr1,cheang2024gr2}. World-action models such as LingBot-VA, Motus, and DreamZero integrate future-video and action generation, allowing predictive representations learned from video to inform manipulation \citep{li2026lingbotva,bi2025motus,dreamzero2026}. Related advances in world modeling explore scalable pretraining and interactive simulation \citep{li2026wallwm,wu2026zimablue,huang2026solarwm,rui2026biwm,wang2026behaviorworldgen}. To reduce the cost of predictive control, architectural approaches remove explicit future generation, use compact predictive features, or decouple imagination from control \citep{yuan2026fastwam,chen2026lawam,imagewam2026,wang2026glancewam}. Fast-WAM uses a Wan2.2-5B video backbone and removes future generation from its main inference path. MECo-WAM and PFD build on Fast-WAM: the former introduces training-time geometric supervision, while the latter transfers future-conditioned action corrections into a current-observation policy \citep{zhang2026mecowam,fang2026pfd}. WAM-Cache reuses attention keys and values across action chunks to reduce video prefill costs~\citep{ding2027wamcache}. Step distillation offers a complementary approach that retains the generative pipeline. Flash-WAM follows this approach through modality-specific consistency functions for the different video and action noise regimes \citep{akbari2026flashwam}.

In the sequential WAM considered here, both generative branches are trained with linear flow matching \citep{lipman2023flowmatching}. Let $x_0$ denote a clean sample and $\kappa$ its conditioning input. At noise level $\sigma\in[0,1]$, the interpolated state is $x_\sigma=(1-\sigma)x_0+\sigma\epsilon$, where $\epsilon\sim\mathcal N(0,I)$. Given sample--condition pairs from the training distribution $p_{\mathrm{data}}$, the velocity model $u_\theta$ is trained with
\begin{equation}
\mathcal L_{\mathrm{FM}}(\theta)
=\mathbb E_{(x_0,\kappa)\sim p_{\mathrm{data}},\,\sigma,\,\epsilon}\!
\bigl\|u_{\theta}(x_{\sigma},\sigma,\kappa)-(\epsilon-x_0)\bigr\|_2^2.
\label{eq:flow-matching}
\end{equation}
The corresponding clean estimate is $\hat x_0^\theta=x_\sigma-\sigma u_\theta(x_\sigma,\sigma,\kappa)$. Under this convention, $\sigma=1$ corresponds to Gaussian noise and $\sigma=0$ to clean data. Video and action variables below denote the corresponding model latents.

Let $c$ denote the available observation history, action history, and language instruction, and let $v_0$ and $a_0$ denote a clean future video and a clean action sequence. A sequential WAM first predicts a future video conditioned on $c$, then generates an action sequence conditioned on both that future and $c$, giving the factorization
\begin{equation}
q_{\theta}(v_0,a_0\mid c)
=q_{\theta}(v_0\mid c)q_{\theta}(a_0\mid v_0,c).
\label{eq:wam-factorization}
\end{equation}
The video and action samplers, denoted by $V_\theta$ and $A_\theta$, generate $\tilde v_0=V_\theta(\epsilon_v,c)$ and $\tilde a_0=A_\theta(\epsilon_a;\tilde v_0,c)$ from independent Gaussian initializations $\epsilon_v$ and $\epsilon_a$. For warm starts, \citet{anand2026justaddnoise} analyze how the noise level balances fidelity to an existing sample with adaptation to a new condition, which is relevant to the choice of noise level in RAR.

\subsection{Distribution Matching Distillation}
Progressive distillation compresses teacher sampling steps, while consistency models learn mappings that agree along a sampling trajectory \citep{salimans2022progressive,song2023consistency,luo2023latentconsistency,kim2023ctm}. Diff-Instruct and DMD formulate distribution-level objectives for few-step generation \citep{luo2023diffinstruct,yin2024dmd}. Consistency distillation and DMD are parallel approaches to step distillation. Within DMD, we match actions conditioned on student-generated futures and use the resulting action feedback to guide video distillation.

A student sampler $G_\theta$ generates $\tilde x_0=G_\theta(\epsilon,\kappa)$ with distribution $q_\theta(x_0\mid\kappa)$, while a frozen teacher represents the target distribution $p_T(x_0\mid\kappa)$. Perturbing the sample gives $\tilde x_\sigma=(1-\sigma)\tilde x_0+\sigma\epsilon'$, where $\epsilon'$ is an independent standard Gaussian draw. DMD seeks to reduce the reverse Kullback--Leibler (KL) divergence between the resulting noised distributions $q_{\theta,\sigma}$ and $p_{T,\sigma}$ over a range of noise levels. The teacher score estimates $s_T(x,\sigma,\kappa)\approx\nabla_x\log p_{T,\sigma}(x\mid\kappa)$, while an online fake score model estimates $s_F(x,\sigma,\kappa)\approx\nabla_x\log q_{\theta,\sigma}(x\mid\kappa)$. Together, these estimates provide the sample-space DM gradient \citep{yin2024dmd}:
\[
g_{\mathrm{DM}}=w_\sigma\operatorname{sg}\!\left[
s_F(\tilde x_\sigma,\sigma,\kappa)-s_T(\tilde x_\sigma,\sigma,\kappa)\right],
\]
where $w_\sigma\geq0$ absorbs the noise-level weighting and the perturbation Jacobian factor $1-\sigma$, and $\operatorname{sg}$ denotes stop-gradient. The corresponding DM loss is implemented as a stopped-target surrogate \citep{liu2025decoupleddmd}:
\[
\mathcal L_{\mathrm{DM}}
=\tfrac12\mathbb E\bigl\|\tilde x_0-
\operatorname{sg}[\tilde x_0-g_{\mathrm{DM}}]\bigr\|_2^2.
\]
Backpropagation through the student sampler gives
\begin{equation}
\nabla_\theta\mathcal L_{\mathrm{DM}}
=\mathbb E_{\kappa,\epsilon,\sigma,\epsilon'}\!\left[
\left(\frac{\partial G_\theta(\epsilon,\kappa)}{\partial\theta}\right)^{\!\top}
g_{\mathrm{DM}}\right].
\label{eq:dmd-surrogate-gradient}
\end{equation}
The target is recomputed for each update and remains constant during differentiation.

Building on this formulation, DMD2 removes the paired regression requirement, stabilizes score estimation through more frequent fake-model updates, and incorporates adversarial supervision \citep{yin2024dmd2}. Subsequent variants address diversity loss and unreliable distillation gradients \citep{wu2026diversity,chen2026dataforcing,lu2025adversarial,bai2026adaptive,wu2026delta}. Continuous-Time Distribution Matching extends supervision to randomized continuous training timesteps and velocity-extrapolated latents to reduce integration errors in few-step sampling \citep{liu2026cdm}. In robot control, OneDP transfers the conditional action distribution of a multi-step diffusion policy to a one-step generator \citep{wang2025onedp}. These developments motivate distribution matching for efficient generation, while the sequential WAM formulation additionally requires specifying the generated video conditions under which actions are matched and how the action objective contributes to video distillation.

\section{Method}

\begin{figure}[!ht]
\centering
\includegraphics[width=\linewidth]{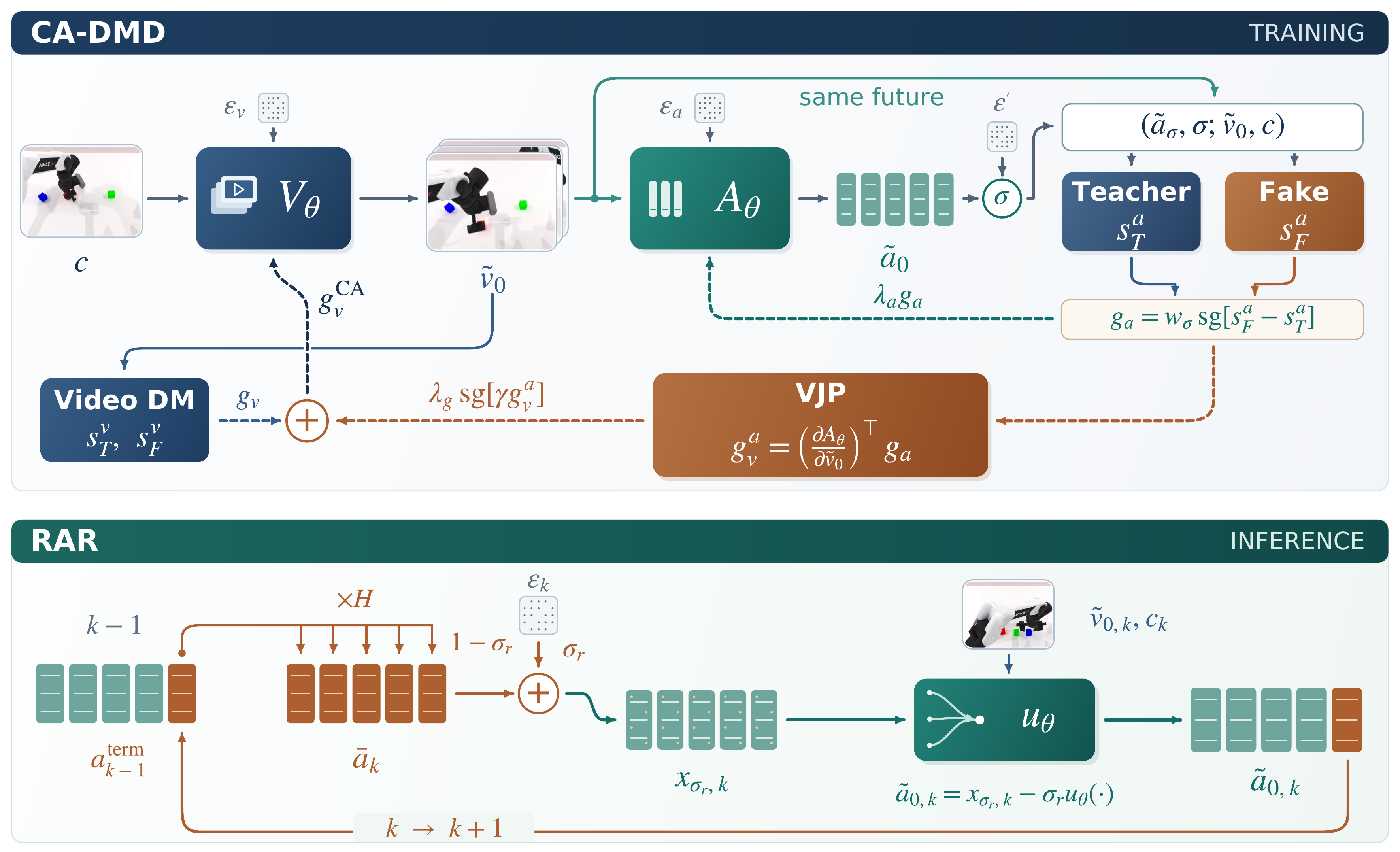}
\caption{Overview of CoRe-WAM. Top: CA-DMD aligns action matching by conditioning the action sampler and both the frozen teacher and online fake action score models on the same student-generated future. For the video update, a VJP propagates the action DM gradient through the action sampler to the generated future, providing action feedback alongside the video DM gradient. Bottom: RAR repeats the preceding terminal action latent to construct a proposal, perturbs it with noise, and refines it under the current video prediction. The refined terminal action latent is stored to construct the next proposal.}
\label{fig:method-overview}
\end{figure}

We propose CoRe-WAM, a framework that combines CA-DMD for distilling the video and action samplers with RAR for recurrent execution. During training, condition alignment evaluates action distribution matching under student-generated futures to supervise the action sampler. A vector--Jacobian product (VJP) propagates the action DM gradient through the action sampler to the generated video. We combine this action-guided gradient with the video DM gradient to train the video sampler. During execution, RAR initializes each subsequent chunk from the final action latent of the preceding chunk and refines it under the current video prediction. Figure~\ref{fig:method-overview} presents the training and inference procedures.

\subsection{Condition-Aligned Distribution Matching Distillation}

\paragraph{Condition-aligned action matching.}
For sequential WAMs, a direct branch-wise DMD adaptation evaluates the video DM loss on student-generated futures and the action DM loss under the corresponding ground-truth future frames in the training data. During inference, the action sampler instead receives student-generated futures, creating a conditioning mismatch.

Let $p_T(v_0,a_0\mid c)$ denote the joint teacher distribution. The factorization in Eq.~\eqref{eq:wam-factorization} gives
\begin{equation}
\begin{aligned}
&D_{\mathrm{KL}}\!\left(
q_{\theta}(v_0,a_0\mid c)\,\|\,p_T(v_0,a_0\mid c)
\right) \\
&\quad=
D_{\mathrm{KL}}\!\left(
q_{\theta}(v_0\mid c)\,\|\,p_T(v_0\mid c)
\right) +
\mathbb E_{v_0\sim q_{\theta}(\cdot\mid c)}
\!\left[
D_{\mathrm{KL}}\!\left(
q_{\theta}(a_0\mid v_0,c)\,\|\,p_T(a_0\mid v_0,c)
\right)
\right].
\end{aligned}
\label{eq:joint-kl-chain-rule}
\end{equation}
The first term matches the video marginals, while the second matches conditional action distributions averaged over student-generated futures. Therefore, we evaluate action matching under a sampled student future $\tilde v_0=V_{\theta}(\epsilon_v,c)$, shared by the action sampler and both action score models. The resulting action is denoted as $\tilde a_0=A_{\theta}(\epsilon_a;\tilde v_0,c)$.

Let $g_v$ and $g_a$ denote the video and action DM gradients with respect to the generated samples. We compute $g_v$ from a perturbed student future and $g_a$ from the perturbed action $\tilde a_{\sigma}=(1-\sigma)\tilde a_0+\sigma\epsilon'$:
\begin{equation}
g_a=w_{\sigma}\operatorname{sg}\!\left[
s_F^a(\tilde a_{\sigma},\sigma;\tilde v_0,c)
-s_T^a(\tilde a_{\sigma},\sigma;\tilde v_0,c)
\right].
\label{eq:conditional-action-direction}
\end{equation}

\Needspace{5\baselineskip}
The fake score model learns the conditional action distribution from student-generated actions paired with their corresponding student-generated futures.

\paragraph{Action-guided video update.}
Condition alignment brings action matching to student-generated futures. To make video distillation account for the actions generated from these futures, we propagate the action DM gradient back to the video condition. Let $\ell_a=\tfrac12\|\tilde a_0-\operatorname{sg}[\tilde a_0-g_a]\|_2^2$ denote the per-sample action DM surrogate. Its gradient with respect to the video condition is computed through the action sampler by a VJP:
\begin{equation}
g_v^a=\nabla_{\tilde v_0}\ell_a
=\left(\frac{\partial A_{\theta}(\epsilon_a;\tilde v_0,c)}{\partial\tilde v_0}\right)^{\!\top}g_a.
\label{eq:action-video-vjp}
\end{equation}
This action-guided video gradient captures how changes in the generated future affect the local action DM surrogate, which complements video distribution matching with downstream action feedback.

We compute the direct action update and the action-guided video update separately so that their strengths can be controlled independently. The magnitude of $g_v^a$ also depends on the sensitivity of the action sampler to its video condition. We therefore calibrate this gradient relative to the video DM gradient before combining them:
\begin{equation}
g_v^{\mathrm{CA}}=g_v+\lambda_g\operatorname{sg}[\gamma g_v^a].
\label{eq:ca-video-update}
\end{equation}
For each sample, $\gamma$ estimates the ratio of the root mean square (RMS) of a reference video DM gradient to that of $g_v^a$. The weight $\lambda_g\geq0$ controls the action-guided contribution without rescaling the direct action term.

The combined video gradient $g_v^{\mathrm{CA}}$ defines the video term of the student objective. We retain the direct action DM loss driven by $g_a$ under the aligned video condition, together with the paired action flow-matching loss $\mathcal L_{\mathrm{FM}}^a$ from the original WAM.

\Needspace{5\baselineskip}
With weights $\lambda_a,\lambda_{\mathrm{FM}}\geq0$, the student objective is
\begin{equation}
\mathcal L_{\mathrm{student}}
=\tfrac12\mathbb E\bigl\|\tilde v_0-\operatorname{sg}[\tilde v_0-g_v^{\mathrm{CA}}]\bigr\|_2^2
+\tfrac{\lambda_a}{2}\mathbb E\bigl\|\tilde a_0-\operatorname{sg}[\tilde a_0-g_a]\bigr\|_2^2
+\lambda_{\mathrm{FM}}\mathcal L_{\mathrm{FM}}^a.
\label{eq:ca-student-objective}
\end{equation}
In the direct action term, $\tilde a_0=A_{\theta}(\epsilon_a;\operatorname{sg}[\tilde v_0],c)$ detaches the video condition. This avoids adding the video-feedback path again, since it is incorporated separately through $g_v^{\mathrm{CA}}$. The computed DM gradients, $g_v^a$, and $\gamma$ are treated as constants during the student update, avoiding second-order differentiation through the VJP. \appref{app:ca-theory} derives this update from a local DM surrogate.

\subsection{Recurrent Action Refinement}
\label{sec:rar}

While CA-DMD supports few-step video and action generation within each chunk, closed-loop manipulation also involves temporal dependencies across chunk boundaries. We therefore introduce RAR to reuse recent action information when initializing the next chunk. Specifically, RAR constructs a proposal by repeating the terminal action latent of the preceding chunk, perturbs it with noise, and refines it under the current context and video prediction. This provides an initialization informed by recent actions while allowing new observations to guide the generated action sequence. The refinement requires one action evaluation per recurrent chunk and no additional training.

For each subsequent chunk $k$, we construct the proposal by repeating the preceding chunk's final action latent, $a_{k-1}^{\mathrm{term}}$, with $\bar a_{k,h}=a_{k-1}^{\mathrm{term}}$ for $h=1,\ldots,H$, where $H$ is the latent sequence length. We then perturb the proposal at noise level $\sigma_r\in(0,1]$:
\begin{equation}
x_{\sigma_r,k}=(1-\sigma_r)\bar a_k+\sigma_r\epsilon_k,
\qquad \epsilon_k\sim\mathcal N(0,I).
\end{equation}
Conditioned on the current context $c_k$ and the generated future $\tilde v_{0,k}$, the action sampler refines this noisy proposal into a clean action estimate with one evaluation:
\begin{equation}
\begin{aligned}
\tilde a_{0,k}
&=x_{\sigma_r,k}-\sigma_r u_{\theta}(x_{\sigma_r,k},\sigma_r;\tilde v_{0,k},c_k)\\
&=\bar a_k+\sigma_r\!\left[
\epsilon_k-\bar a_k-u_{\theta}(x_{\sigma_r,k},\sigma_r;\tilde v_{0,k},c_k)\right].
\end{aligned}
\label{eq:rar-refinement}
\end{equation}
The preceding action influences the initialization, while the current observation and future determine how it is revised. In our RoboTwin implementation, the terminal action latent represents the last 16 actions of a 32-action prediction. Repeating the terminal action latent therefore does not constrain the output to a constant action sequence. Thus, RAR reuses recent action information across chunks while incorporating updated visual conditions through a single action evaluation.

\section{Experiments}
\label{sec:experiments}

We measure manipulation success and inference latency at different sampling budgets and assess the contributions of condition alignment, action-guided video updates, and recurrent refinement.

\subsection{Experimental Setup}

\paragraph{Benchmarks.}
RoboTwin~2.0 comprises 50 bimanual manipulation tasks \citep{chen2025robotwin2}. We evaluate each task on the Clean and Randomized splits. The Randomized split introduces distractor objects and varies lighting, background textures, and table height. We average success rates across tasks within each split and give both splits equal weight in the overall score.

LIBERO evaluates language-conditioned manipulation across four suites \citep{liu2023libero}. Each suite contains 10 tasks and 500 demonstrations. Spatial, Object, and Goal vary the spatial relations among objects, the identity of the target object, and the task objective, respectively. The Long suite requires policies to compose multiple skills within a single episode. We distill a separate policy for each suite and report per-suite success rates and their mean.

LIBERO-Plus evaluates robustness to changes in camera viewpoint, initial robot state, language instructions, lighting, background textures, sensor noise, and object layout \citep{fei2025liberoplus}. We evaluate the policy distilled on the original LIBERO-Long demonstrations without further training on perturbed data. We report success rates for each of the seven categories and compute overall success by pooling all 2,519 cases in the Long suite.

\Needspace{10\baselineskip}
\paragraph{Models and comparisons.}
We build on LingBot-VA, retaining its shared video--action backbone and action representation. The student and fake score model are initialized from the frozen teacher. Local baselines are reduced-NFE teacher sampling and vanilla joint video--action DMD (Joint DMD). We also include latent consistency model (LCM) and Flash-WAM success rates~\citep{luo2023latentconsistency,akbari2026flashwam}, with Joint LCM on RoboTwin 2.0 and video-only LCM on LIBERO. NFE denotes video/action evaluations per recurrent chunk. Published results reported in Flash-WAM~\citep{akbari2026flashwam} are marked by $\dagger$, with averages retained as reported. \appref{app:cross-backbone} reports results for the same distillation method on FastWAM-IDM and Motus in sequential VGM$\rightarrow$IDM mode.

\subsection{Main Results}
\paragraph{RoboTwin 2.0.}
On RoboTwin 2.0, we conducted 100 trials per task on each split. Our method achieves $87.80\%$ success on Clean and $78.98\%$ on Randomized, averaging $83.39\%$ as shown in Table~\ref{tab:robotwin}. Compared with the reduced-NFE teacher, which achieves $54.50\%$ average success, our method improves performance by $28.89$ percentage points. It also outperforms Joint DMD by $17.52$ and $16.42$ percentage points on Clean and Randomized, respectively. We additionally include published Joint LCM and Flash-WAM results as references for consistency-based step distillation~\citep{luo2023latentconsistency,akbari2026flashwam}, whereas CA-DMD follows a distribution-matching formulation. At the stronger 1v2a budget, CoRe-WAM achieves $88.88\%$ on Clean and $83.08\%$ on Randomized, averaging $85.98\%$. The additional action evaluation improves Randomized success while retaining one video evaluation.

\begin{table}[!htbp]
\centering
\begin{minipage}{0.80\textwidth}
\centering
\small
\setlength{\tabcolsep}{3pt}
\renewcommand{\arraystretch}{1.10}
\setlength{\abovecaptionskip}{4pt}
\caption{RoboTwin 2.0 success rates (\%). Bold marks the best reduced-NFE result at each sampling budget.}
\label{tab:robotwin}
\begin{tabular*}{\linewidth}{@{\extracolsep{\fill}}lcccc@{}}
\toprule
Method & NFE & Clean & Rand. & Avg. \\
\midrule
$\pi_0^\dagger$ & -- & 65.92 & 58.40 & 62.20 \\
$\pi_{0.5}^\dagger$ & -- & 82.74 & 76.76 & 79.80 \\
X-VLA$^\dagger$ & -- & 72.90 & 72.80 & 72.80 \\
Motus$^\dagger$ & -- & 88.66 & 87.02 & 87.80 \\
LingBot-VA$^\dagger$ & $25/50$ & 91.64 & 90.86 & 91.25 \\
\midrule
LingBot-VA (reduced NFE) & $1/1$ & 56.52 & 52.48 & 54.50 \\
LingBot-VA + Joint LCM$^\dagger$ & $1/1$ & 39.68 & 32.96 & 36.32 \\
LingBot-VA + Flash-WAM$^\dagger$ & $1/1$ & 82.56 & \textbf{80.26} & 81.41 \\
\midrule
LingBot-VA + Joint DMD & $1/1$ & 70.28 & 62.56 & 66.42 \\
\rowcolor{black!5}
\textbf{Ours} & $1/1$ & \textbf{87.80} & 78.98 & \textbf{83.39} \\
\midrule
LingBot-VA + Flash-WAM$^\dagger$ & $1/2$ & 88.42 & 82.66 & 85.54 \\
\rowcolor{black!5}
\textbf{Ours} & $1/2$ & \textbf{88.88} & \textbf{83.08} & \textbf{85.98} \\
\bottomrule
\end{tabular*}
\end{minipage}
\end{table}

\paragraph{LIBERO.}
Across the four LIBERO suites, our method achieves an average success rate of $97.75\%$, compared with $95.85\%$ for Joint DMD and $91.60\%$ for the reduced-NFE teacher (Table~\ref{tab:libero}). Relative to Joint DMD, our method improves Spatial, Goal, and Long by $3.80$, $1.80$, and $2.20$ percentage points, respectively, while Object is $0.20$ points lower. The gains across Spatial, Goal, and Long support the effectiveness of the complete method under different task requirements, including spatial relationships and longer action sequences. On Object, both methods already achieve approximately $99\%$ success, leaving limited room for further improvement. Our method remains within $0.85$ percentage points of the original teacher average, indicating a favorable balance between manipulation performance and sampling cost.

\begin{table}[!htbp]
\centering
\begin{minipage}{0.80\textwidth}
\centering
\fontsize{8.5}{11.5}\selectfont
\setlength{\tabcolsep}{2pt}
\renewcommand{\arraystretch}{1.08}
\setlength{\abovecaptionskip}{4pt}
\caption{LIBERO success rates (\%). Avg. reports the four-suite mean. Bold marks the best reduced-NFE result.}
\label{tab:libero}
\begin{tabular*}{\linewidth}{@{\extracolsep{\fill}}lcccccc@{}}
\toprule
Method & NFE & Spatial & Object & Goal & Long & Avg. \\
\midrule
$\pi_0^\dagger$ & -- & 96.80 & 98.80 & 95.80 & 85.20 & 94.10 \\
X-VLA$^\dagger$ & -- & 98.20 & 98.60 & 97.80 & 97.60 & 98.10 \\
LingBot-VA$^\dagger$ & $20/50$ & 98.50 & 99.80 & 98.00 & 98.30 & 98.60 \\
\midrule
LingBot-VA (reduced NFE) & $1/1$ & 90.80 & 97.40 & 87.00 & 91.20 & 91.60 \\
LingBot-VA + Video-only LCM$^\dagger$ & $1/1$ & 95.00 & 91.50 & 95.00 & 95.40 & 94.20 \\
LingBot-VA + Flash-WAM$^\dagger$ & $1/1$ & 96.00 & 92.60 & 96.00 & 95.80 & 95.10 \\
\midrule
LingBot-VA + Joint DMD & $1/1$ & 93.60 & \textbf{99.00} & 96.20 & 94.60 & 95.85 \\
\rowcolor{black!5}
\textbf{Ours} & $1/1$ & \textbf{97.40} & 98.80 & \textbf{98.00} & \textbf{96.80} & \textbf{97.75} \\
\bottomrule
\end{tabular*}
\end{minipage}
\end{table}

\begin{table}[!htbp]
\centering
\begin{minipage}{0.80\textwidth}
\centering
\fontsize{8.5}{11.5}\selectfont
\setlength{\tabcolsep}{2pt}
\renewcommand{\arraystretch}{1.10}
\setlength{\abovecaptionskip}{4pt}
\caption{LIBERO-Plus Long success rates (\%). Overall pools all 2,519 cases. Bold marks the best reduced-NFE result.}
\label{tab:libero-plus}
\begin{tabular*}{\linewidth}{@{\extracolsep{\fill}}>{\raggedright\arraybackslash}p{0.245\linewidth}rrrrrrrr@{}}
\toprule
Method & Camera & State & Lang. & Light. & Bkgd. & Noise & Layout & Overall \\
\midrule
LingBot-VA (teacher) & 46.30 & 89.82 & 92.69 & 81.39 & 69.90 & 56.35 & 86.22 & 73.40 \\
\midrule
LingBot-VA (reduced NFE) & 33.41 & 79.39 & 82.51 & 71.53 & 62.63 & 40.76 & 81.09 & 62.76 \\
Joint DMD & 36.04 & 83.21 & 85.38 & 75.55 & 60.55 & 39.20 & 81.73 & 64.23 \\
\rowcolor{black!5}
\textbf{Ours} & \textbf{48.93} & \textbf{90.08} & \textbf{95.56} & \textbf{79.93} & \textbf{73.36} & \textbf{54.57} & \textbf{87.18} & \textbf{74.35} \\
\bottomrule
\end{tabular*}
\end{minipage}
\end{table}

\paragraph{LIBERO-Plus.}
For LIBERO-Plus, we focus on the challenging Long suite to evaluate robustness in tasks requiring extended action sequences, where perturbations may affect multiple stages of execution. Our method achieves $74.35\%$ overall success (Table~\ref{tab:libero-plus}), exceeding the original teacher at $73.40\%$ by $0.95$ percentage points. Compared with Joint DMD and the reduced-NFE teacher, the overall gains are $10.12$ and $11.59$ percentage points, respectively.

Our method outperforms Joint DMD across all seven perturbation categories and the original teacher in five categories, with lighting and sensor noise being the exceptions. These results support the effectiveness of the complete method when long-horizon manipulation is combined with distribution shifts, showing improved robustness at the reduced sampling budget in the evaluated setting.

\subsection{Inference Efficiency}
\label{sec:inference-efficiency}

\begin{wraptable}{r}{0.54\textwidth}
\centering
\footnotesize
\setlength{\tabcolsep}{2pt}
\renewcommand{\arraystretch}{1.10}
\setlength{\abovecaptionskip}{4pt}
\caption{Mean generation latency per recurrent chunk on an NVIDIA PRO~6000 GPU. Speedup is relative to the original LingBot-VA teacher.}
\label{tab:runtime}
\begin{tabular*}{\linewidth}{@{\extracolsep{\fill}}>{\raggedright\arraybackslash}p{0.27\linewidth}rrrr@{}}
\toprule
Method & \shortstack{Video\\(ms)} & \shortstack{Action\\(ms)} & \shortstack{Total\\(ms)} & Speedup \\
\midrule
LingBot-VA teacher & 1862.56 & 3581.15 & 5443.70 & $1.00\times$ \\
Joint DMD & 151.67 & 142.38 & 294.04 & $18.51\times$ \\
Flash-WAM & 147.75 & 142.39 & 290.14 & $18.76\times$ \\
\rowcolor{black!5}
\textbf{Ours} & \textbf{143.81} & \textbf{137.58} & \textbf{281.38} & $\mathbf{19.35\times}$ \\
\bottomrule
\end{tabular*}
\end{wraptable}

On RoboTwin 2.0, we measure the per chunk inference latency of video and action generation using an NVIDIA PRO~6000 GPU under the same timing scope for all four methods. Table~\ref{tab:runtime} reports mean latency for recurrent chunks, excluding episode initialization. Our method reduces total generation latency from $5443.70$ to $281.38$\,ms, yielding a $19.35\times$ speedup over the original teacher. Both branches contribute to this reduction, with video and action latencies of $143.81$ and $137.58$\,ms, respectively. The VJP is evaluated only during training and adds no inference computation, while RAR retains one action evaluation for each subsequent chunk.

\begin{wraptable}{r}{0.54\textwidth}
\centering
\footnotesize
\setlength{\tabcolsep}{2pt}
\renewcommand{\arraystretch}{1.10}
\setlength{\abovecaptionskip}{4pt}
\caption{Mean control-loop completion time on successful RGB block-ranking rollouts.}
\label{tab:control-loop-lingbot}
\begin{tabular*}{\linewidth}{@{\extracolsep{\fill}}w{l}{0.54\linewidth}w{r}{0.42\linewidth}@{}}
\toprule
Method & Completion time (s) \\
\midrule
LingBot-VA teacher & 231.62 \\
Joint DMD & 128.50 \\
Flash-WAM & 119.39 \\
\rowcolor{black!5}
\textbf{Ours} & \textbf{110.64} \\
\bottomrule
\end{tabular*}
\end{wraptable}

We also time the full control loop on the same GPU. We run each method 10 times in each of three RGB block-ranking scenarios. Timing starts at the first control iteration and ends when the evaluator confirms task success. It includes model generation, action execution, environment stepping, and rendering. On successful rollouts, CoRe-WAM takes $110.64$\,s on average, compared with $128.50$\,s for Joint DMD and $119.39$\,s for Flash-WAM (Table~\ref{tab:control-loop-lingbot}).

\subsection{Component Analysis}

In this analysis, we examine condition alignment, the action-guided video update, and RAR through a cumulative ablation on LIBERO-Plus Long (Table~\ref{tab:component-ablation}). \appref{app:robotwin-components} examines the components individually and in combination on 25 RoboTwin 2.0 tasks.

\begin{table}[!htbp]
\centering
\begin{minipage}{0.80\linewidth}
\centering
\small
\setlength{\tabcolsep}{4pt}
\renewcommand{\arraystretch}{1.10}
\setlength{\abovecaptionskip}{4pt}
\caption{Cumulative ablation on LIBERO-Plus Long (success rates, \%).}
\label{tab:component-ablation}
\begin{tabular*}{\linewidth}{@{\extracolsep{\fill}}>{\raggedright\arraybackslash}p{0.37\linewidth}cccr@{}}
\toprule
Variant & \shortstack{Student\\future} & VJP & RAR & \shortstack{Success\\(\%)} \\
\midrule
Joint DMD & -- & -- & -- & 64.23 \\
+ Condition alignment & $\checkmark$ & -- & -- & 67.49 \\
+ VJP & $\checkmark$ & $\checkmark$ & -- & 72.89 \\
\rowcolor{black!5}
\textbf{+ RAR (Ours)} & $\checkmark$ & $\checkmark$ & $\checkmark$ & \textbf{74.35} \\
\bottomrule
\end{tabular*}
\end{minipage}
\end{table}

Starting from Joint DMD at $64.23\%$, conditioning action generation and both action score models on the same student-generated future increases success to $67.49\%$ ($+3.26$ percentage points). This improvement supports aligning action distillation with the video conditions encountered at inference. With condition alignment retained, enabling VJP further increases success to $72.89\%$ ($+5.40$ points), supporting the incorporation of the action DM loss into video distillation alongside video distribution matching.

Adding RAR to the same trained checkpoint increases success from 72.89\% to 74.35\% (+1.46 percentage points). Both variants use two action evaluations for the first chunk and one for each subsequent chunk, while they differ only in whether subsequent chunks use Gaussian initialization or RAR. This additional gain supports recurrent action refinement as a complement to condition-aligned distillation, bringing the total improvement over Joint DMD to 10.12 percentage points.

\begin{wrapfigure}{r}{0.39\linewidth}
\centering
\includegraphics[width=\linewidth]{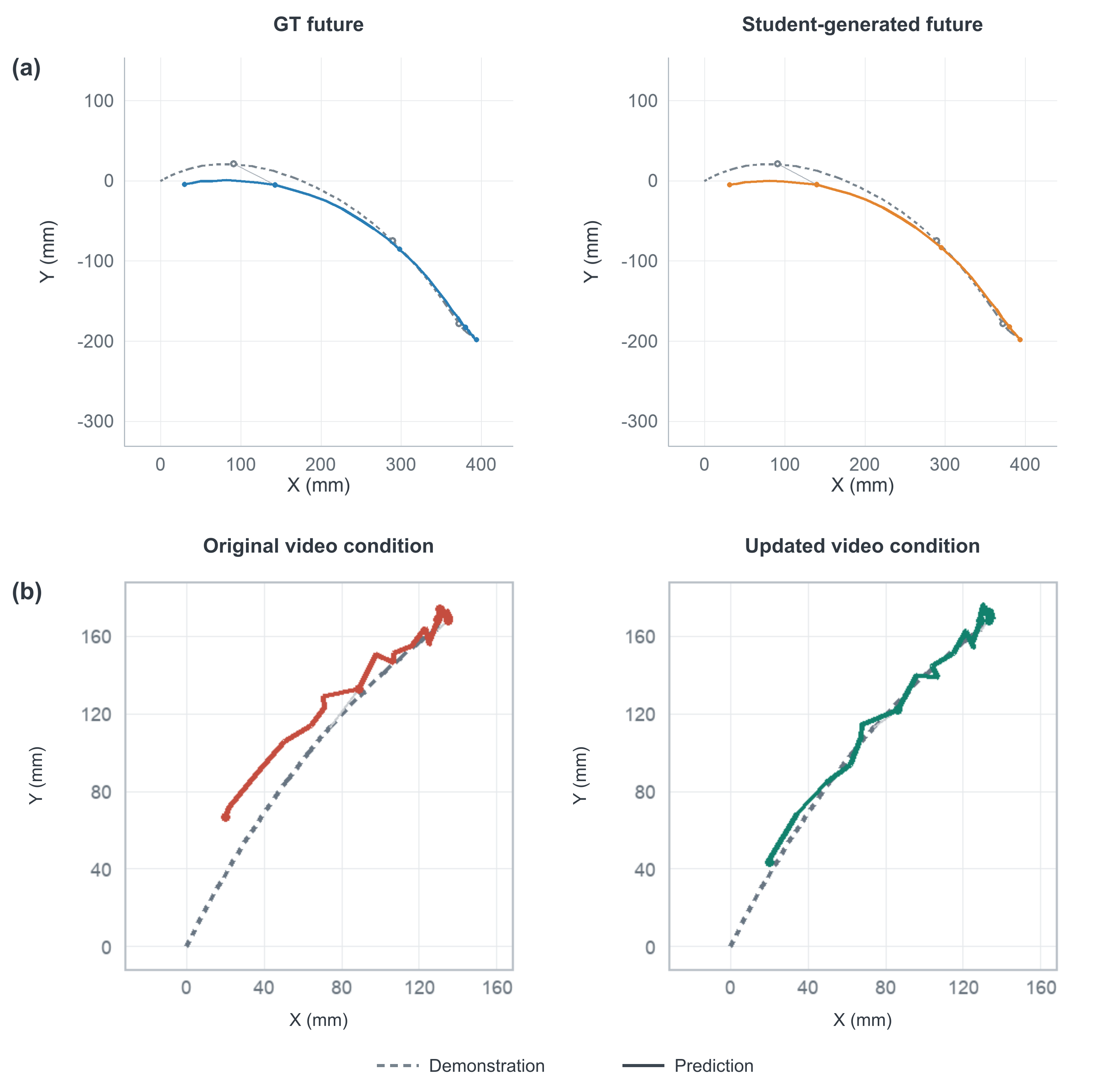}
\caption{Mean XY trajectories (50 snippets, mm). (a) Teacher: ground-truth vs.\ student futures. (b) Student: before/after the $-g_v^a$ update. Dashed gray/solid: demonstrations/predictions.}
\label{fig:video-intervention}
\end{wrapfigure}

\paragraph{Effect of video conditioning.}
To assess the reliability of teacher action predictions under student-generated futures, we compare the same frozen 50-step teacher under ground-truth and student-generated video conditions (Figure~\ref{fig:video-intervention}(a)). Across 50 randomly selected RoboTwin 2.0 RGB block-ranking snippets, we report mean per-snippet XYZ root mean square errors (RMSEs), which measure positional deviations from the paired demonstrations across all three coordinates. The mean RMSE decreases from $19.983$\,mm under ground-truth futures to $18.839$\,mm under student-generated futures, a $5.7\%$ reduction. These results indicate that the teacher retains comparable average action accuracy under the evaluated generated conditions.

We further examine whether action supervision improves student predictions by guiding changes to the video condition. With the student parameters and action noise fixed, we adjust the video along $-g_v^a$ and regenerate actions. Across 50 randomly selected 32-action snippets, the mean XYZ RMSE decreases from $17.17$ to $12.20$\,mm ($28.9\%$; Figure~\ref{fig:video-intervention}(b)), indicating the positive effect of action-guided video feedback. The two diagnostics probe different aspects of conditioning: teacher supervision under generated futures and the local response of student actions to changes in those futures. Their trajectory-level measurements complement the closed-loop success results, but do not by themselves establish task completion or robustness beyond the evaluated snippets. \appref{app:teacher-score-diagnostics} extends the teacher diagnostic to eight tasks and tests whether the action DM update direction improves control.

\subsection{Qualitative Results}
\begin{figure}[!ht]
\centering
\includegraphics[width=0.80\linewidth]{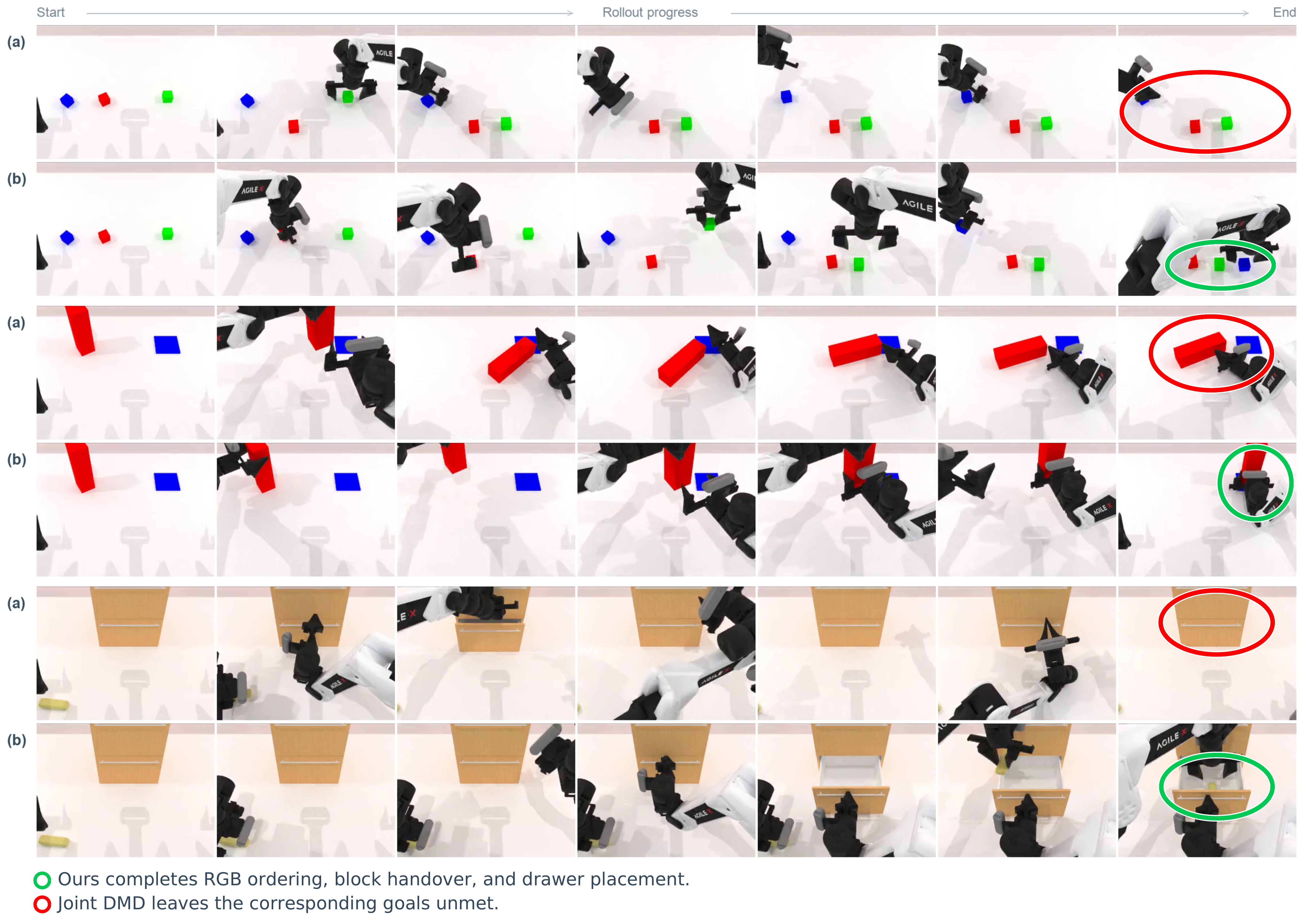}
\caption{Qualitative comparison on RoboTwin 2.0. From top to bottom, the task groups show RGB block ranking, bimanual block handover, and opening a drawer to place an object inside. Within each group, (a) shows Joint DMD and (b) shows Ours. Red and green circles highlight unmet and completed target configurations, respectively.}
\label{fig:qual-robotwin}
\end{figure}

In this section, we examine selected closed-loop rollouts on RoboTwin 2.0. Figure~\ref{fig:qual-robotwin} compares Joint DMD and our method on RGB block ranking, bimanual block handover, and opening a drawer to place an object inside. The green circles highlight our completed target configurations: the red--green--blue arrangement, the red block held by the receiving gripper, and the object inside the opened drawer. The red circles highlight the corresponding failures of Joint DMD: incomplete block ordering, an unsuccessful handover, and a closed drawer in the final observation. Together, these selected sequences illustrate differences in object placement and coordination across successive manipulation stages, providing qualitative context for the aggregate success rates reported in our quantitative evaluation. The intermediate frames provide context for these endpoints by showing the preceding object motions and gripper interactions as each selected rollout progresses.

\appref{app:qual-libero} shows two LIBERO-Plus tasks with altered camera viewpoints.

\FloatBarrier
\section{Conclusion}

We propose CoRe-WAM for efficient inference in sequential world-action models. CA-DMD aligns action distillation with student-generated futures and incorporates downstream action feedback into video distillation. RAR complements this training by refining a proposal derived from recent actions under the current video prediction. Across three benchmarks, CoRe-WAM improves upon Joint DMD at 1v1a per recurrent chunk. On RoboTwin 2.0, it achieves a $19.35\times$ speedup in mean recurrent-chunk generation latency over the original teacher.

\subsubsection*{Acknowledgments}
This work was supported in part by the National Natural Science Foundation of China \mbox{(92570101, 62472381)} and the Earth System Big Data Platform of the School of Earth Sciences, Zhejiang University.

\subsection*{AI use statement}
In this work, we used generative AI tools for grammar checking and language polishing. We reviewed all AI-assisted edits to ensure that they preserved the intended meaning and technical content. We take full responsibility for the final content of this work, including all text, claims, and artifacts.

\clearpage
\renewcommand{\bibpreamble}{\interlinepenalty=10000\relax}
\setlength{\bibsep}{5pt plus 1pt minus 1pt}
\bibliography{references}
\bibliographystyle{iclr2027_conference}

\clearpage
\appendix
\bigskip

\title{Appendix}
{\centering
    {\huge \bf Appendix}

    {\Large \bf CoRe-WAM: Condition-Aligned Distillation and Recurrent Action Refinement for Efficient World-Action Models}

}

\section{Discussions and Limitations}
\label{app:additional-discussion}

In this section, we discuss the rationale behind the main design choices, relate them to our empirical findings, and identify a direction for improving recurrent refinement. Since the action sampler receives student-generated futures at inference, CA-DMD evaluates action distribution matching under these same conditions. This choice is consistent with LingBot-VA, which conditions action generation on predicted video representations and incorporates noisy video conditioning during training~\citep{li2026lingbotva}. To complement this conditional supervision, we retain video distribution matching and paired action flow matching to supervise video generation and preserve action learning from demonstrations. The paired diagnostic in Figure~\ref{fig:video-intervention}(a) further shows comparable mean teacher action errors under ground-truth and student-generated futures, supporting the practical relevance of teacher predictions under the evaluated generated conditions.

Beyond aligning the conditioning inputs, CA-DMD explicitly incorporates the action DM loss into video distillation through a VJP. Separating the direct action update from video feedback allows their strengths to be controlled independently. Since the feedback magnitude also depends on the sensitivity of the action sampler to its video input, RMS calibration balances it relative to the video DM gradient. Empirically, the controlled VJP ablation supports this action-guided update, improving success by $5.40$ percentage points with the remaining training and inference settings unchanged (Table~\ref{tab:component-ablation}).

The distribution-level objective also accommodates multiple valid action sequences without prescribing a fixed teacher trajectory for each noise input~\citep{chi2023diffusionpolicy,yin2024dmd,wang2025onedp}. Complementing this within-chunk learning, RAR incorporates recent actions into the initialization of subsequent chunks and refines them under the current video condition. The refinement noise level controls how much of the preceding action proposal is retained at initialization. We keep $\sigma_r$ fixed within each suite. An alternative for future work is to adjust the noise level at each chunk based on the current observation and recent actions.

\section{More Details of Recurrent Action Refinement}
\label{app:rar-denoising}

\subsection{Recurrent generation and evaluation budget}

At the beginning of each episode, the recurrent state is cleared. The first future video is generated with one evaluation, and the first action chunk is initialized from Gaussian noise and generated with two action evaluations. Its terminal action latent is stored for the next prediction. For each subsequent chunk in the 1v1a setting, RAR repeats the stored latent across the action horizon, perturbs the proposal, and performs one refinement under the current observation and generated future, following Eq.~\eqref{eq:rar-refinement}. The terminal latent of the refined chunk then replaces the stored state. This procedure follows the denoising principle explored in image editing and action generation~\citep{meng2022sdedit,li2026ofp}, without additional training.

For an episode of $T$ chunks, the total video and action evaluation counts are $T$ and $T+1$, respectively. The average budgets are therefore $1$ video and $1+1/T$ action evaluations per chunk, or $2+1/T$ in total. The 1v1a notation and recurrent-chunk latency refer to chunks after initialization.

We set $\sigma_r=0.9$ for the Spatial, Object, and Goal suites of LIBERO and $\sigma_r=0.5$ for RoboTwin~2.0, LIBERO-Long, and LIBERO-Plus Long. We perturb the proposal and start refinement at the same physical noise level.

Table~\ref{tab:rar-noise} compares refinement noise levels on RoboTwin 2.0 Clean tasks. The main setting, $\sigma_r=0.5$, performs best among the three tested values. Lower noise retains more of the preceding action proposal, whereas higher noise permits greater revision under the current condition.

\begin{table}[!ht]
\centering
\small
\setlength{\tabcolsep}{3pt}
\renewcommand{\arraystretch}{1.10}
\caption{RAR noise-level sensitivity on RoboTwin 2.0 Clean (success rates, \%).}
\label{tab:rar-noise}
\begin{tabular*}{\linewidth}{@{\extracolsep{\fill}}lccc@{}}
\toprule
Noise level $\sigma_r$ & 0.25 & 0.50 & 0.75 \\
\midrule
Success (\%) & 71.12 & \textbf{87.80} & 84.48 \\
\bottomrule
\end{tabular*}
\end{table}

At $\sigma_r=1$, the proposal coefficient vanishes and Eq.~\eqref{eq:rar-refinement} becomes the one-evaluation Gaussian-start update, which defines a Gaussian control for recurrent chunks.

\subsection{Warm-start proposal comparison}
\label{app:rar-warm-start}

Diffusion planners can reuse a previous plan by adding noise and denoising the result under the latest observation~\citep{janner2022diffuser,chi2023diffusionpolicy}. One-Step Flow Policy (OFP) combines self-distillation with a warm start at inference~\citep{li2026ofp}. We compare the OFP-style proposal with RAR using the same CoRe-WAM student and inference settings.

Let $a^{\mathrm{low}}_{1:H_{\mathrm{act}}}$ denote the previous chunk of $H_{\mathrm{act}}=32$ low-level actions. In OFP, after executing a prefix of length $h_{\mathrm{exec}}<H_{\mathrm{act}}$, the policy shifts the remaining actions to the front and fills the vacated positions with copies of the last action. On RoboTwin~2.0, RAR concatenates two copies of the last 16 actions. In low-level action coordinates, the two proposals are
\begingroup
\begin{equation}
\begin{aligned}
\bar a_{\mathrm{OFP}}^{\mathrm{low}}
&=\bigl[a^{\mathrm{low}}_{h_{\mathrm{exec}}+1:H_{\mathrm{act}}},
\underbrace{a^{\mathrm{low}}_{H_{\mathrm{act}}},\ldots,a^{\mathrm{low}}_{H_{\mathrm{act}}}}_{h_{\mathrm{exec}}\text{ copies}}\bigr],\\
\bar a_{\mathrm{RAR}}^{\mathrm{low}}
&=\bigl[a^{\mathrm{low}}_{17:32},
a^{\mathrm{low}}_{17:32}\bigr].
\end{aligned}
\label{eq:app-warm-start-proposals}
\end{equation}
\endgroup

The final action latent in Section~\ref{sec:rar} encodes the entire 16-action segment, including the variation between successive actions. Our RoboTwin~2.0 evaluator executes the last 16 actions of the first chunk and all 32 actions of each subsequent chunk. For both initializations, we perturb the proposal and refine it using the current observation and predicted future. On the 12-task subset, RAR yields higher success rates on both splits (Table~\ref{tab:warm-start-comparison}).

\begin{table}[!htbp]
\centering\small
\begin{minipage}{0.70\linewidth}
\centering
\caption{Warm-start comparison on a 12-task RoboTwin 2.0 subset (success rates, \%). Each split contains 600 trials.}
\label{tab:warm-start-comparison}
\begin{tabular*}{\linewidth}{@{\extracolsep{\fill}}lrr@{}}
\toprule
Initialization & Clean & Rand. \\
\midrule
OFP-style warm start & 80.33 & 67.83 \\
RAR & \textbf{84.83} & \textbf{78.00} \\
\bottomrule
\end{tabular*}
\end{minipage}
\end{table}

\subsection{Noise-level validation}
\label{app:rar-held-out}

We additionally compare the three noise levels on a held-out validation split covering 10 RoboTwin 2.0 Clean tasks, with 50 trials per task. This split is independent of the main evaluation set and used only for this additional noise comparison, with the CoRe-WAM checkpoint and all other hyperparameters fixed. The setting used on RoboTwin~2.0, $\sigma_r=0.50$, also achieves the highest success rate on the held-out split (Table~\ref{tab:rar-held-out}). Increasing $\sigma_r$ to $0.75$ reduces success from $90.40\%$ to $88.20\%$. The lower success at $0.25$ may arise from retaining too much of the historical proposal, limiting adaptation to the current observation and predicted future.

\begin{table}[!htbp]
\centering\small
\begin{minipage}{0.70\linewidth}
\centering
\caption{Noise-level comparison on the held-out validation split.}
\label{tab:rar-held-out}
\begin{tabular*}{\linewidth}{@{\extracolsep{\fill}}crr@{}}
\toprule
Noise level $\sigma_r$ & Successes / Trials & Success (\%) \\
\midrule
0.25 & 173/500 & 34.60 \\
0.50 & 452/500 & \textbf{90.40} \\
0.75 & 441/500 & 88.20 \\
\bottomrule
\end{tabular*}
\end{minipage}
\end{table}

\FloatBarrier

\subsection{Denoising interpretation}

This section explains the denoising interpretation of the RAR refinement in Eq.~\eqref{eq:rar-refinement}. Specifically, the update $x_{\sigma}-\sigma u$ gives a conditional mean estimate of the clean action under an ideal flow-matching model.

For a fixed condition $\kappa$ and noise level $\sigma$, let
$x_{\sigma}=(1-\sigma)a_0+\sigma\epsilon$, where
$a_0\sim p(a_0\mid\kappa)$ and $\epsilon\sim\mathcal N(0,I)$ are independent.
The population minimizer of the squared-error flow-matching objective is
$u^*(x_{\sigma},\sigma,\kappa)
=\mathbb E[\epsilon-a_0\mid x_{\sigma},\kappa]$.
Consequently,
\begin{equation}
\hat a_0^*(x_{\sigma},\sigma,\kappa)
=x_{\sigma}-\sigma u^*(x_{\sigma},\sigma,\kappa)
=\mathbb E[a_0\mid x_{\sigma},\kappa].
\label{eq:rar-conditional-mean}
\end{equation}
Thus, the ideal update estimates the clean action from its noisy observation under the given condition \citep{lipman2023flowmatching,kim2025flowdps}.

RAR uses this same update form with the distilled velocity $u_{\theta}$, the perturbed historical proposal $x_{\sigma_r,k}$, and the current condition $\kappa_k=(\tilde v_{0,k},c_k)$. However, the distilled velocity need not equal $u^*$, and the historical proposal need not follow the current clean action distribution. The identity therefore provides an interpretation of the refinement operation, rather than a guarantee that RAR computes the exact conditional mean or preserves temporal continuity.

\section{Gradient Derivation and Local Objective}
\label{app:ca-theory}

We explain how the action DM gradient contributes to video learning and how the resulting calibrated directions are implemented through the student objective. We first separate the direct action path from the path through video generation, which explains the gradient detachment used in training. We then construct fixed regression targets and verify that the resulting local objective produces the intended student update.

\subsection{Action and Video Gradient Paths}
\label{app:ca-gradient-paths}

We start from the action DM surrogate to derive the feedback received by the generated video. Before independent weighting and RMS calibration, let $\tilde v_0=V_{\theta}(\epsilon_v,c)$ and $\tilde a_0=A_{\theta}(\epsilon_a;\tilde v_0,c)$, with the video condition differentiable. At the current student iterate, the action DM gradient $g_a$ and the stopped target in
\[
\ell_a=\tfrac12\bigl\|\tilde a_0-\operatorname{sg}[\tilde a_0-g_a]\bigr\|_2^2
\]
are held fixed during differentiation. The residual gives the action gradient, and the chain rule propagates it to the video input:
\[
\nabla_{\tilde a_0}\ell_a=g_a, \qquad \nabla_{\tilde v_0}\ell_a=\left(\frac{\partial A_{\theta}(\epsilon_a;\tilde v_0,c)}{\partial\tilde v_0}\right)^{\!\top}g_a=g_v^a.
\]
This recovers the VJP in Eq.~\eqref{eq:action-video-vjp}. With parameters, action noise, and the stopped target fixed, $-g_v^a$ is a local descent direction for this surrogate in the video condition whenever $g_v^a\neq0$.

We next trace the action gradient to the model parameters to distinguish direct action learning from feedback through video generation. Substituting $\tilde v_0=V_{\theta}(\epsilon_v,c)$ gives
\begin{equation}
\nabla_{\theta}\ell_a=\left(\frac{\partial A_{\theta}(\epsilon_a;\operatorname{sg}[\tilde v_0],c)}{\partial\theta}\right)^{\!\top}g_a+\left(\frac{\partial V_{\theta}(\epsilon_v,c)}{\partial\theta}\right)^{\!\top}g_v^a.
\label{eq:app-action-parameter-paths}
\end{equation}
The first term differentiates the action sampler with its video input fixed. The second term follows the dependence of the generated video on the parameters. This decomposition remains valid when the samplers share parameters, since the two terms correspond to distinct computational paths.

We use this decomposition to explain the detached video condition in the direct action loss. CA-DMD incorporates the video-feedback path through the calibrated direction $g_v^{\mathrm{CA}}$. Keeping the video input differentiable in the direct action term would introduce an additional contribution along that path. We therefore detach this input so that $\lambda_a$ weights the direct action path, while $\lambda_g$ controls the separately calibrated video feedback. The following section verifies how these choices are realized by the student objective.

\subsection{Local Objective for the Calibrated Update}
\label{app:ca-local-objective}

We now construct a local objective whose gradient at the current iterate matches that of Eq.~\eqref{eq:ca-student-objective}, making the two gradient paths and their independent weighting explicit. The construction turns each computed direction into a fixed regression target by subtracting it from the current output. At iteration $n$, let $\bar v_n=V_{\theta_n}(\epsilon_v,c)$ and $\bar a_n=A_{\theta_n}(\epsilon_a;\bar v_n,c)$. Compute $g_v$, $g_a$, $g_v^a$, and $\gamma$ at this iterate and define
\begin{equation}
b_{v,n}=\bar v_n-g_v-\lambda_g\gamma g_v^a, \qquad b_{a,n}=\bar a_n-g_a.
\label{eq:app-local-targets}
\end{equation}
These targets are held fixed during the student update. At $\theta_n$, the video residual is therefore $g_v+\lambda_g\gamma g_v^a$, and the action residual is $g_a$.

We form a local objective from these targets, keeping the direct action condition fixed as required by the gradient-path decomposition:
\begin{equation}
S_n(\theta)=\tfrac12\mathbb E\bigl\|V_{\theta}(\epsilon_v,c)-b_{v,n}\bigr\|_2^2+\tfrac{\lambda_a}{2}\mathbb E\bigl\|A_{\theta}(\epsilon_a;\bar v_n,c)-b_{a,n}\bigr\|_2^2+\lambda_{\mathrm{FM}}\mathcal L_{\mathrm{FM}}^a(\theta).
\label{eq:app-local-objective}
\end{equation}
The first term applies the combined video direction, the second applies the independently weighted direct action direction, and the third retains the paired action flow-matching loss.

We differentiate this objective to check that these terms reproduce the implemented student gradient. Let $J_v$ denote the parameter Jacobian of the video sampler and $J_a$ the parameter Jacobian of the action sampler with its video input fixed, both evaluated at $\theta_n$. Assuming finite moments and valid differentiation under expectations, the residuals defined above give
\begin{equation}
\nabla_{\theta}S_n(\theta_n)=\mathbb E\!\left[J_v^{\top}(g_v+\lambda_g\gamma g_v^a)+\lambda_a J_a^{\top}g_a\right]+\lambda_{\mathrm{FM}}\nabla_{\theta}\mathcal L_{\mathrm{FM}}^a(\theta_n).
\label{eq:app-local-objective-gradient}
\end{equation}
This is the student gradient specified by Eqs.~\eqref{eq:ca-video-update}--\eqref{eq:ca-student-objective}. The identity uses the computed directions as constants and therefore also holds when the score models are approximate. If the direct action term and the video-feedback term use independent action-noise draws, each direction and fixed target is paired with its corresponding sample.

We finally clarify how this local construction is applied during training. The directions and targets are recomputed at each iteration and remain constant during the corresponding student differentiation. In particular, stopping gradients through the computed VJP and RMS scale avoids second-order differentiation. Thus, $S_n$ characterizes the implemented gradient at the current iterate. This identity characterizes the current-iterate surrogate update, rather than the gradient of the joint KL in Eq.~\eqref{eq:joint-kl-chain-rule}.
\section{Implementation Details and Additional Results}
\label{app:implementation-details}

\subsection{Training and implementation}

Training alternates between updates of the fake score models and the student, while keeping the teacher fixed. Table~\ref{tab:training-configuration} summarizes the optimization settings, followed by implementation details of the action DM contributions and their gradient handling. Warmup lengths count the updates of each optimizer separately.

\begin{table}[!ht]
\centering
\small
\setlength{\tabcolsep}{3pt}
\renewcommand{\arraystretch}{1.12}
\caption{Training configuration for CA-DMD.}
\label{tab:training-configuration}
\begin{tabular*}{\linewidth}{@{\extracolsep{\fill}}p{0.29\linewidth}p{0.68\linewidth}@{}}
\toprule
Setting & Implementation \\
\midrule
Optimizer & AdamW for student and fake score models, $\beta=(0.9,0.999)$, $\epsilon=10^{-8}$, weight decay $0$ \\
Learning rates & Student: $5\times10^{-7}$, fake: $10^{-6}$ \\
Learning-rate schedule & 100 optimizer updates of warmup for each model, then constant \\
Batch size & One GPU, micro-batch $1$, accumulation $8$, effective batch $8$ per optimizer update \\
Training duration & 2,000 outer steps, 2,000 fake and 400 student updates \\
Update schedule & Student:fake $=1:5$, fake first at every outer step, student every fifth outer step \\
Loss coefficients & $\lambda_v=1$, $\lambda_a=0.1$, $\lambda_{\mathrm{FM}}=1$, $\lambda_g=0.01$ \\
RMS calibration & Per-sample ratio, denominator floor $10^{-12}$, cap $100$ on $\gamma$ \\
\bottomrule
\end{tabular*}
\end{table}

To compute the direct action DM loss and the action-guided video update, we use independent action-noise draws under the same generated future. The action DM gradient is recomputed for each draw and paired with the corresponding action sample. Squared errors are summed over latent dimensions, with reduction factors incorporated into the DM gradients before constructing the stopped targets.

\Needspace{6\baselineskip}
\looseness=-1
For the action-guided video update, we compute $g_v^a$ through a VJP without forming the full Jacobian. We then calibrate its magnitude relative to the video DM gradient $g_v$. The per-sample scale in Eq.~\eqref{eq:ca-video-update} is
\[
\gamma=\min\!\left\{\frac{\operatorname{RMS}(g_v)}{\max\{\operatorname{RMS}(g_v^a),10^{-12}\}},100\right\}, \qquad \operatorname{RMS}(z)=\frac{\|z\|_2}{\sqrt{d_z}},
\]
where $d_z$ is the number of scalar latent elements in $z$. Both gradients are evaluated at the same generated future. The coefficient $\lambda_g$ scales the calibrated feedback in video-latent space before backpropagation through the video sampler, while $\lambda_a$ separately weights the direct action DM loss.

During the student update, the computed DM directions, the VJP output, and the calibration scale are treated as constants. In particular, detaching the VJP output and $\gamma$ avoids second-order differentiation, while gradients through the video and action sampler outputs remain available for student learning.

\subsection{Distillation across backbones}
\label{app:cross-backbone}

We apply the same distillation formulation to FastWAM-IDM and Motus in sequential VGM$\rightarrow$IDM mode, which first predicts a future video and then generates actions conditioned on that prediction \citep{yuan2026fastwam,bi2025motus}. We use the community-released FastWAM-IDM checkpoint\footnote{\url{https://huggingface.co/armanakbari4/fastwam-robotwin-idm-50k}} and the official Motus checkpoint. Within each backbone, Joint DMD and our method use the same sampling budget. The distilled policies are evaluated on all 50 RoboTwin 2.0 tasks, with 50 trials per task in each split.

\begin{table}[!htbp]
\centering\small
\setlength{\tabcolsep}{3pt}
\renewcommand{\arraystretch}{1.10}
\caption{Distillation across backbones on RoboTwin 2.0 (success rates, \%). NFE denotes video/action evaluations. Published teacher references are marked by $\dagger$; the Motus teacher reference uses joint video--action generation. Average is the mean of Clean and Randomized. Bold marks the best distilled result within each backbone.}
\label{tab:cross-backbone}
\begin{tabular*}{\linewidth}{@{\extracolsep{\fill}}lcrrr@{}}
\toprule
Backbone / Method & NFE & Clean & Rand. & Avg. \\
\midrule
FastWAM-IDM teacher$^\dagger$ & $10/10$ & 91.16 & 91.34 & 91.25 \\
FastWAM-IDM + Joint DMD & $1/1$ & 77.52 & 75.92 & 76.72 \\
FastWAM-IDM + Ours & $1/1$ & \textbf{90.64} & \textbf{90.32} & \textbf{90.48} \\
\midrule
Motus teacher (joint)$^\dagger$ & $10/10$ & 88.66 & 87.02 & 87.84 \\
Motus (VGM$\rightarrow$IDM) + Joint DMD & $1/1$ & 80.48 & 76.04 & 78.26 \\
Motus (VGM$\rightarrow$IDM) + Ours & $1/1$ & \textbf{82.40} & \textbf{81.44} & \textbf{81.92} \\
\bottomrule
\end{tabular*}
\end{table}

Table~\ref{tab:cross-backbone} shows higher success than Joint DMD on both splits for both backbones, supporting the applicability of CA-DMD beyond LingBot-VA. The distilled FastWAM-IDM policy retains explicit future generation at 1v1a and achieves success rates close to those reported for the current-observation Fast-WAM policy and its extensions \citep{yuan2026fastwam,zhang2026mecowam,fang2026pfd}. Absolute success rates also depend on the base policy and its training and inference design, so these methods provide indirect comparisons for step distillation; the within-backbone comparisons assess our method under matched sampling budgets.

\subsection{FastWAM-IDM generation and control-loop timing}
\label{app:control-loop-timing}

We measure FastWAM-IDM generation latency and successful control-loop completion time (Table~\ref{tab:fast-idm-timing}). We use the same three RGB block-ranking scenarios and timing procedure as in Section~\ref{sec:inference-efficiency}. Our method reduces generation time relative to the original multi-step teacher and achieves shorter mean successful completion times than both the teacher and directly reduced NFE. These results show that the measured control-loop benefit extends beyond LingBot-VA. Published latency values from other WAMs additionally depend on hardware and timing protocols; they provide context rather than a controlled comparison of step-distillation methods.

\begin{table}[!htbp]
\centering\small
\caption{FastWAM-IDM timing. Control-loop completion times are means over successful rollouts.}
\label{tab:fast-idm-timing}
\begin{tabular*}{\linewidth}{@{\extracolsep{\fill}}lrr@{}}
\toprule
Method & \shortstack{Generation\\(ms/chunk)} & \shortstack{Control-loop completion\\(s)} \\
\midrule
Original teacher & 789.19 & 58.28 \\
Directly reduced NFE & \textbf{181.49} & 46.76 \\
Ours & 202.92 & \textbf{39.77} \\
\bottomrule
\end{tabular*}
\end{table}

\FloatBarrier
\subsection{Component ablation on RoboTwin 2.0}
\label{app:robotwin-components}

To examine individual component contributions, we evaluate a 25-task RoboTwin 2.0 subset with 50 trials per task in each of the Clean and Randomized splits. Table~\ref{tab:robotwin-component-ablation} reports the average over the two splits. Each component improves success when added individually to Joint DMD. RAR further improves CA-DMD during recurrent execution.

\begin{table}[!htbp]
\centering\small
\caption{Component ablation on a 25-task RoboTwin 2.0 subset. Success is averaged over Clean and Randomized. Student future denotes condition alignment (CA).}
\label{tab:robotwin-component-ablation}
\begin{tabular*}{\linewidth}{@{\extracolsep{\fill}}lcccr@{}}
\toprule
Variant & \shortstack{Student\\future} & VJP & RAR & Success (\%) \\
\midrule
Joint DMD & -- & -- & -- & 66.20 \\
+ CA only & $\checkmark$ & -- & -- & 70.12 \\
+ VJP only & -- & $\checkmark$ & -- & 68.04 \\
+ RAR only & -- & -- & $\checkmark$ & 70.32 \\
+ CA + VJP (CA-DMD) & $\checkmark$ & $\checkmark$ & -- & 78.60 \\
+ CA + VJP + RAR (Ours) & $\checkmark$ & $\checkmark$ & $\checkmark$ & \textbf{83.08} \\
\bottomrule
\end{tabular*}
\end{table}

In the VJP-only variant, the action sampler and both score models use ground-truth futures. The VJP is evaluated through the action sampler at this condition and incorporated into the video update as in Eq.~\eqref{eq:ca-video-update}. The remaining variants separate condition alignment, action-guided video feedback, and recurrent initialization.

\FloatBarrier
\subsection{Teacher-action and DMD-direction diagnostics}
\label{app:teacher-score-diagnostics}

We extend the teacher-action diagnostic to eight RoboTwin 2.0 Clean tasks. Table~\ref{tab:teacher-cross-task} compares teacher XYZ RMSE under ground-truth and student-generated futures for one selected single-arm action snippet per task. The cases include both increased and decreased RMSE under generated futures. The task-level columns separately compare Joint DMD and CA-only on the same tasks and scene seeds, with 50 closed-loop trials per task. CA-only improves success even in cases where the teacher's snippet-level RMSE is higher under student-generated futures. RMSE measures agreement with demonstration actions, whereas condition alignment adapts action supervision to the video conditions encountered at inference.

\begin{table}[!htbp]
\centering\small
\setlength{\tabcolsep}{3pt}
\caption{Teacher-action RMSE on selected single-arm snippets and closed-loop success on the corresponding tasks. Each RMSE pair describes one snippet; each success rate uses 50 trials.}
\label{tab:teacher-cross-task}
\begin{tabular*}{\linewidth}{@{\extracolsep{\fill}}lrrrr@{}}
\toprule
Task & \shortstack{GT-future\\RMSE (mm)} & \shortstack{Student-future\\RMSE (mm)} & \shortstack{Joint DMD\\(\%)} & \shortstack{CA-only\\(\%)} \\
\midrule
\texttt{place\_fan} & 1.275 & 1.918 & 32.00 & 66.00 \\
\texttt{lift\_pot} & 2.394 & 3.266 & 76.00 & 96.00 \\
\texttt{place\_cans\_plasticbox} & 1.180 & 0.839 & 72.00 & 92.00 \\
\texttt{place\_dual\_shoes} & 1.148 & 0.942 & 42.00 & 60.00 \\
\texttt{stack\_blocks\_two} & 1.735 & 1.670 & 82.00 & 100.00 \\
\texttt{stack\_blocks\_three} & 1.403 & 1.224 & 26.00 & 84.00 \\
\texttt{blocks\_ranking\_rgb} & 1.757 & 2.055 & 12.00 & 58.00 \\
\texttt{blocks\_ranking\_size} & 1.500 & 2.270 & 20.00 & 54.00 \\
\bottomrule
\end{tabular*}
\end{table}

To test whether DMD feedback provides useful control guidance, we conduct a paired directional test across these eight tasks, with 25 trials per task (200 paired evaluations per setting). The update direction is $-g_a$, where $g_a$ is the action DM gradient in Eq.~\eqref{eq:conditional-action-direction}. Starting from the same student actions, we compare the original actions with corrections along $-g_a$, the opposite direction, and a random direction of equal magnitude. Following the DMD update direction achieves the highest success in Table~\ref{tab:dmd-direction-test}, supporting its control utility under the evaluated conditions.

\begin{table}[!htbp]
\centering\small
\begin{minipage}{0.85\linewidth}
\centering
\caption{Directional test of DMD feedback over 200 paired evaluations per setting.}
\label{tab:dmd-direction-test}
\begin{tabular*}{\linewidth}{@{\extracolsep{\fill}}lr@{}}
\toprule
Action setting & Average success (\%) \\
\midrule
Original student actions & 73.00 \\
Random correction of equal magnitude & 71.50 \\
Correction opposite to the DMD update & 68.50 \\
Correction along the DMD update & \textbf{80.00} \\
\bottomrule
\end{tabular*}
\end{minipage}
\end{table}

\FloatBarrier

\subsection{Additional results}
\label{app:qual-libero}
In this section, we provide more qualitative results on LIBERO-Plus.

\begin{figure}[!ht]
\centering
\includegraphics[width=0.92\linewidth]{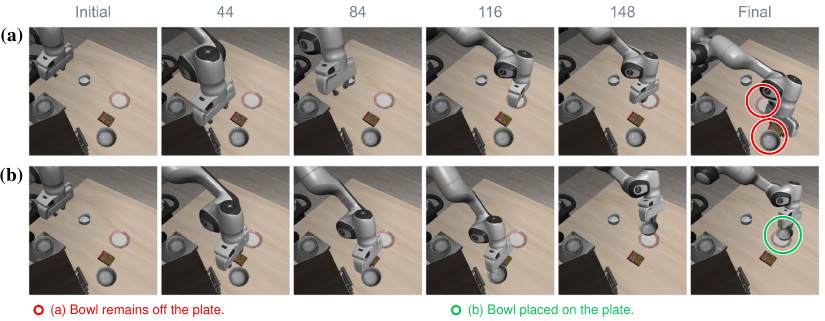}
\caption{Camera-perturbed LIBERO-Plus Spatial task 854. Rows show (a) Joint DMD and (b) Ours. Columns show the initial observation, simulator steps 44, 84, 116, and 148, and the final recorded observation. Our method completes the bowl placement. Red and green circles highlight unmet and completed target configurations, respectively.}
\label{fig:qual-libero}
\end{figure}

Figure~\ref{fig:qual-libero} shows LIBERO-Plus Spatial task 854 under a perturbed camera viewpoint. Our method places the target bowl on the plate at simulator step 159, with the completed placement highlighted by the green circle. In contrast, the red circles show the bowl and plate remaining separate in the displayed Joint DMD rollout, which does not complete the placement within 800 steps. These selected rollouts complement the aggregate success rates.

\begin{figure}[!ht]
\centering
\includegraphics[width=0.92\linewidth]{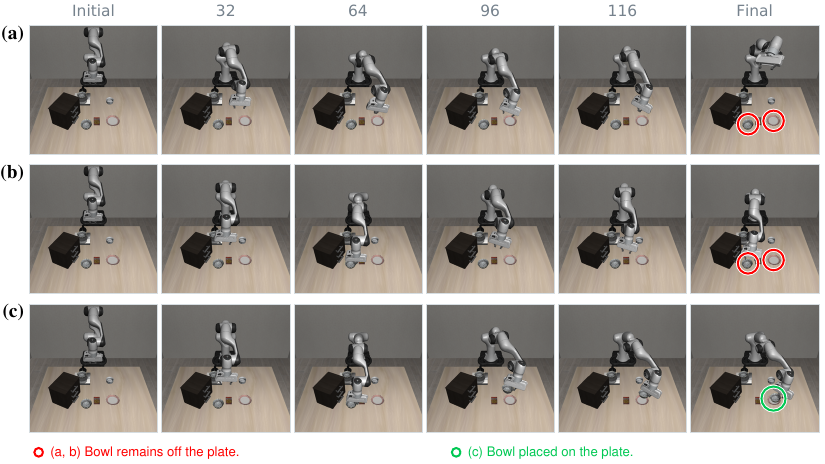}
\caption{Camera-perturbed LIBERO-Plus Spatial task 835. Rows show (a) the reduced-NFE teacher, (b) Joint DMD, and (c) Ours. Columns show the initial observation, simulator steps 32, 64, 96, and 116, and the final recorded observation. Our method completes the manipulation at step 120, while the displayed baselines fail within 800 steps. Red and green circles highlight unmet and completed target configurations, respectively.}
\label{fig:qual-libero-additional}
\end{figure}

Figure~\ref{fig:qual-libero-additional} presents camera-perturbed LIBERO-Plus Spatial task 835 from a distant viewpoint. Our method completes the bowl placement, with the green circle highlighting the bowl on the target plate. For the reduced-NFE teacher and Joint DMD, the red circles show the bowl remaining separate from the plate in the final observations. This example and task 854 supplement the quantitative evaluation on the Long suite.

\end{document}